\documentclass[letterpaper,journal]{IEEEtran}
\usepackage{amsmath,amsfonts}
\usepackage{algorithmic}
\usepackage{algorithm}
\usepackage{array}
\usepackage[caption=false,font=normalsize,labelfont=sf,textfont=sf]{subfig}
\usepackage{textcomp}
\usepackage{stfloats}
\usepackage{url}
\usepackage{verbatim}
\usepackage{graphicx}
\usepackage{cite}
\usepackage{tabularx}
\begin{document}

\title{Tropical Cyclone Recurving Detection Using Deep Learning}

\author{
Niladri B. Puhan$^{1}$,
Hemant Kumar$^{1}$,
P. S. Raghava Reddy$^{1}$,
Sandeep Pattnaik$^{2}$,
Smarth Bansal$^{1}$\\[0.5em]

{\small $^{1}$School of Electrical and Computer Sciences}\\
{\small $^{2}$School of Earth, Ocean and Climate Sciences}\\
{\small Indian Institute of Technology Bhubaneswar, Odisha, India}

\thanks{Corresponding author: Niladri B. Puhan
(email: nbpuhan@iitbbs.ac.in).}
}

\maketitle

\maketitle

\begin{abstract}
This study investigates a deep learning-based temporal anomaly detection
framework for identifying tropical cyclone recurving
events from cyclone-centred infrared satellite imagery. A shared
ImageNet-pretrained ResNet50 backbone extracts features from
image pairs separated by three hours. The extracted features
are concatenated, projected into a 2048-dimensional embedding
space and $L_2$-normalized. Feature adaptation combines a
compactness objective with an Elastic Weight Consolidation
(EWC)-inspired regularizer to learn a normal-reference
representation. Anomaly scores are then computed using the
mean Euclidean distance to the two nearest reference embeddings.
The framework is evaluated on twelve tropical cyclones, with four used for normal-reference training
and eight for testing. For each test sequence, the maximum
anomaly score is selected as a candidate temporal anchor and
compared with the available reference recurving annotations.
Exact temporal alignment is obtained for four cyclones,
while seven exhibit a discrepancy of no more than
three hours. These results indicate the potential
of satellite-based temporal anomaly analysis using deep learning for retrospective
recurving localization. 
\end{abstract}


\section{Introduction}

Tropical cyclones are among the most destructive natural weather phenomena, causing considerable damage through strong winds, heavy rainfall, storm surges and flooding\cite{emanuel2005destructiveness}. Accurate prediction of cyclone tracks is essential for disaster management, evacuation planning and early warnings~\cite{chaudhuri2015trackintensity, chakraborty2025radarassimilation}. Despite advances in satellite observations, numerical weather prediction and computational techniques, predicting sudden changes in cyclone movement remains challenging. Such changes, referred to as cyclone recurving, are influenced by atmospheric steering winds, vertical wind shear, environmental circulation and ocean--atmosphere interactions. Recurving cyclones introduce forecasting uncertainty, as even small changes in atmospheric conditions can lead to considerable deviations from their expected paths. Understanding these directional changes is particularly important over the Bay of Bengal and Arabian Sea, where densely populated coastal regions are highly vulnerable to cyclone-related disasters.

Several studies have investigated tropical cyclone recurving using statistical, climatological and meteorological approaches. Ford et al.~\cite{ford1993recurvature} developed an objective forecasting technique using empirical orthogonal function (EOF) analysis of atmospheric vorticity fields and discriminant analysis to distinguish recurving from straight-moving cyclones. Jayanthi~\cite{jayanthi2000recurving} examined recurving cyclones over the Indian seas and identified potential indicators of recurving through upper-level wind analysis. Zhang et al.~\cite{zhang2013recurvature} employed a decision tree-based approach to identify atmospheric circulation patterns associated with recurving over the western North Pacific. Their study identified several rules based on atmospheric circulation, geopotential heights, environmental winds and cyclone characteristics. Bhattacharya et al.~\cite{bhattacharya2015madi} investigated the unusual movement of Cyclone Madi, which underwent a directional change of nearly $180^{\circ}$ over the Bay of Bengal. Their analysis associated this behaviour with changes in mid-tropospheric moisture, vertical wind shear and atmospheric steering currents.

Climatological studies have examined the characteristics of recurving cyclones over the North Indian Ocean. Bhatla et al.~\cite{bhatla2018climatology} analyzed historical cyclone tracks over the Bay of Bengal and Arabian Sea between 1931 and 2010, reporting a higher occurrence of recurving during the post-monsoon season and over the Bay of Bengal. ~\cite{shuvo2022climatology} identified many recurving cyclones affecting Bangladesh between 1891 and 2019, most of which occurred during the post-monsoon season. Oceanic influences have also been investigated in this context~\cite{chakraborty2023jawad}. Dube et al.~\cite{dube2024recurving} examined the upper-ocean responses associated with three intense recurving cyclones, Vayu, Kyarr and Maha over the Arabian Sea. Their observations revealed sea surface temperature reductions in certain recurving regions, along with variations in latent and sensible heat fluxes. These studies highlight the role of atmospheric and oceanic conditions in cyclone evolution and movement~\cite{baisya2020coupling,jena2024interdecadal,priya2022characteristics,vishwakarma2022amphan,chakraborty2025airsea}.

Recent studies have examined the physical mechanisms underlying unusual cyclone trajectories using numerical weather prediction and case-specific analyses. Pradhan et al.~\cite{pradhan2025mocha} examined the rapid intensification and multiple recurving of Cyclone Mocha over the Bay of Bengal, highlighting the roles of atmospheric troughs and ridges, mid-latitude Rossby wave patterns, and changes in environmental steering flow. \cite{mohandas2025vayu} examined the influence of cloud microphysics on the prediction of Cyclone Vayu (2019). By incorporating improved cloud microphysics and cloud fraction schemes into a convective-scale numerical model, they reported reductions in mean track position errors of approximately 50--100~km for forecast lead times of up to three days. These studies demonstrate that cyclone recurving involves complex interactions among atmospheric circulation, internal cyclone dynamics and environmental conditions.

With advances in deep learning, data-driven approaches have increasingly been explored for analyzing unusual cyclone trajectories. Yue et al.~\cite{yue2026tcutf} proposed a Tropical Cyclone Unusual Track Forecasting (TCUTF) framework combining physics-guided feature engineering, satellite image differences, evidential learning and multi-scale spatio-temporal wavelet analysis. Wang and Li~\cite{wang2026sudden} developed a multi-branch forecasting framework integrating historical cyclone trajectories, ERA5 atmospheric variables and infrared satellite imagery, using a mixture-of-experts architecture and a steering-sensitive cross-track loss. Meng et al.~\cite{meng2026dualattention} developed a hybrid deep learning framework combining frequency-domain attention and temporal feature extraction for tropical cyclone track prediction, demonstrating improved performance near critical turning points. Recent studies have shown that deep learning can improve  cyclone track forecasting~\cite{accarino2023ensemble}. However, Xu et al.~\cite{xu2025suddenturning} reported that existing AI-based weather prediction models face limitations in forecasting sudden-turning tropical cyclones compared with conventional numerical weather
prediction models. However, accurately predicting cyclone recurving remains challenging due to complex atmospheric processes and the limited number of representative recurving cases. Deep learning has also been applied to cyclone intensity estimation, forecasting and rapid-intensification analysis~\cite{bansal2024machband,sharma2025intensification,sharma2025rapidintensification}. Deep learning has also improved rainfall and cloudburst prediction over India~\cite{sharma2023heavyrainfall,trivedi2024rainfall,kumar2026cloudburst}.

Identifying the timing of cyclone recurving is different from
predicting its overall trajectory. Supervised approaches also require representative
recurving and non-recurving samples, which are often limited.
Although satellite imagery provides information about cyclone
evolution, the use of deep learning-based temporal anomaly
detection to examine cyclone recurving remains relatively
unexplored.
In this work, we investigate temporal anomaly detection for
identifying potential recurving events from satellite image
sequences. The approach learns  patterns of cyclone
evolution from normal-reference observations and identifies
unusual changes in cyclone appearance that may be associated
with changes in movement. These deviations are used to
identify candidate time points of recurving. The study examines whether
visual patterns in satellite imagery can help locate important
recurving events.

The main contributions of this work are summarized as follows:
\begin{itemize}
    \item We investigate a two-stream temporal anomaly detection framework that uses cyclone-centred satellite image pairs to capture visual patterns of cyclone evolution and identify deviations from normal-reference observations.

    \item We adapt ImageNet-pretrained ResNet50 features using a compactness objective and an Elastic Weight Consolidation-inspired regularizer to learn a reference representation for nearest-neighbor anomaly scoring.

    \item We evaluate the proposed framework using satellite image sequences from twelve tropical cyclones over the Bay of Bengal and Arabian Sea. Four cyclones are used for training and eight for testing. The experimental analysis examines the temporal alignment of anomaly scores with reference recurving events.

\end{itemize}

The remainder of the paper is organized as follows. 
Section~\ref{sec:methodology} describes the proposed framework.
Section~\ref{sec:results} discusses the anomaly detection 
results and their correspondence with reference recurving 
annotations. Finally, Section~\ref{sec:conclusion} concludes 
the paper and outlines directions for future work.

\section{Proposed Methodology}
\label{sec:methodology}

\subsection{Overview}
\begin{figure*}[!t]
    \centering
    \includegraphics[width=\textwidth]
    {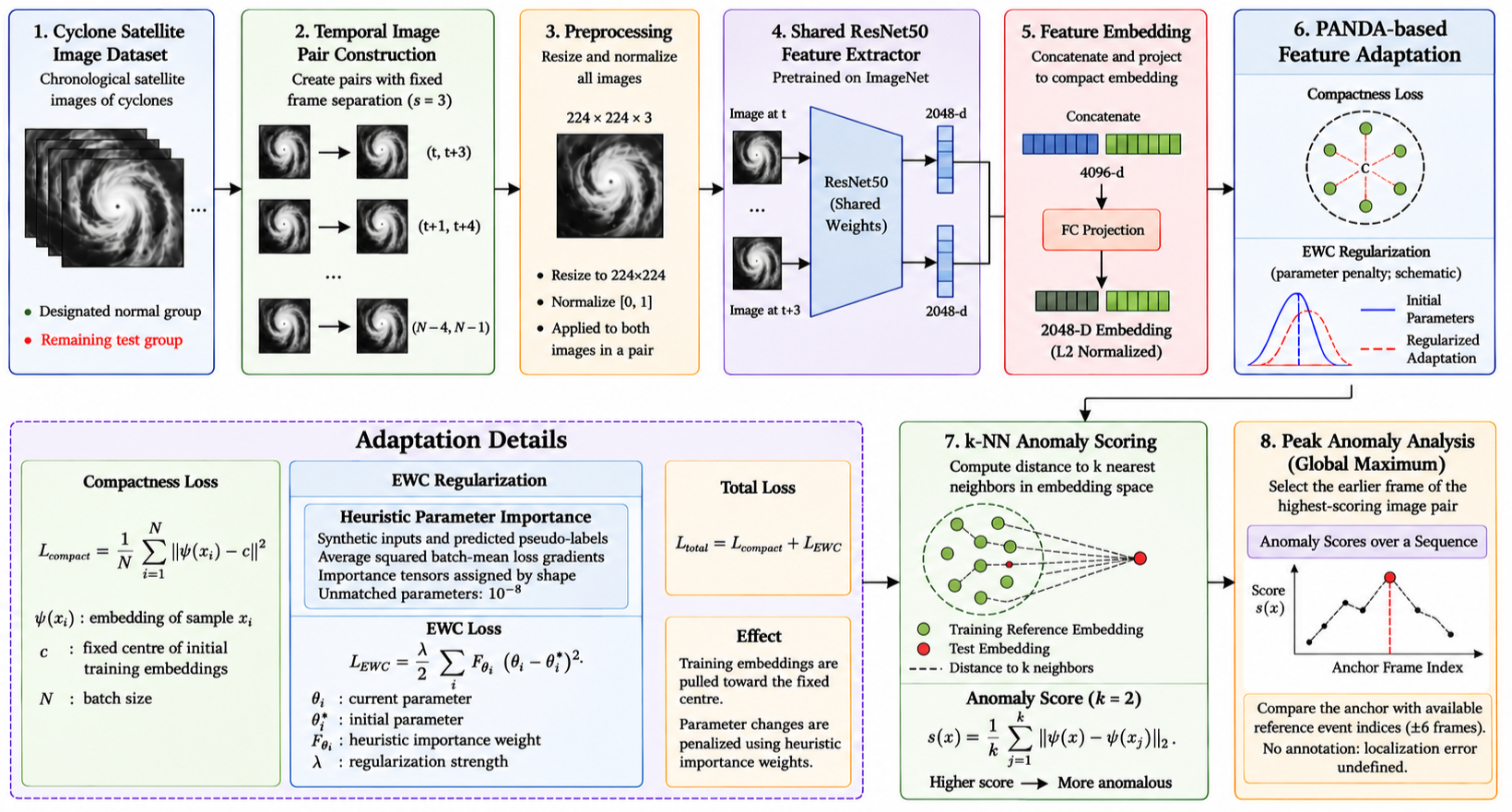}
    \caption{Two-stream framework for temporal anomaly analysis of
    cyclone-centred satellite images. Image pairs separated by three
    frames are encoded using a shared ResNet50 backbone, projected and
    normalized. Feature adaptation and a bank of adapted training
    embeddings support nearest-neighbour scoring. The sequence-wide
    maximum provides a candidate anchor for reference-event comparison.}
    \label{fig:overall_methodology}
\end{figure*}

The framework consists of three stages (Fig.~\ref{fig:overall_methodology}): two-stream deep feature extraction, feature adaptation and anomaly scoring. The input image pair is processed using a shared ResNet50 backbone, and the extracted features are concatenated, then projected into a common embedding space and normalized. The network is then adapted using the normal-reference sequences, and the resulting embeddings form a reference bank. Test-pair embeddings are compared against this bank to obtain the anomaly score. Finally, the highest-scoring pair in each cyclone sequence is selected as a candidate anchor and compared with the available reference recurving annotations.

\begin{figure}[!t]
    \centering
    \includegraphics[width=\columnwidth]{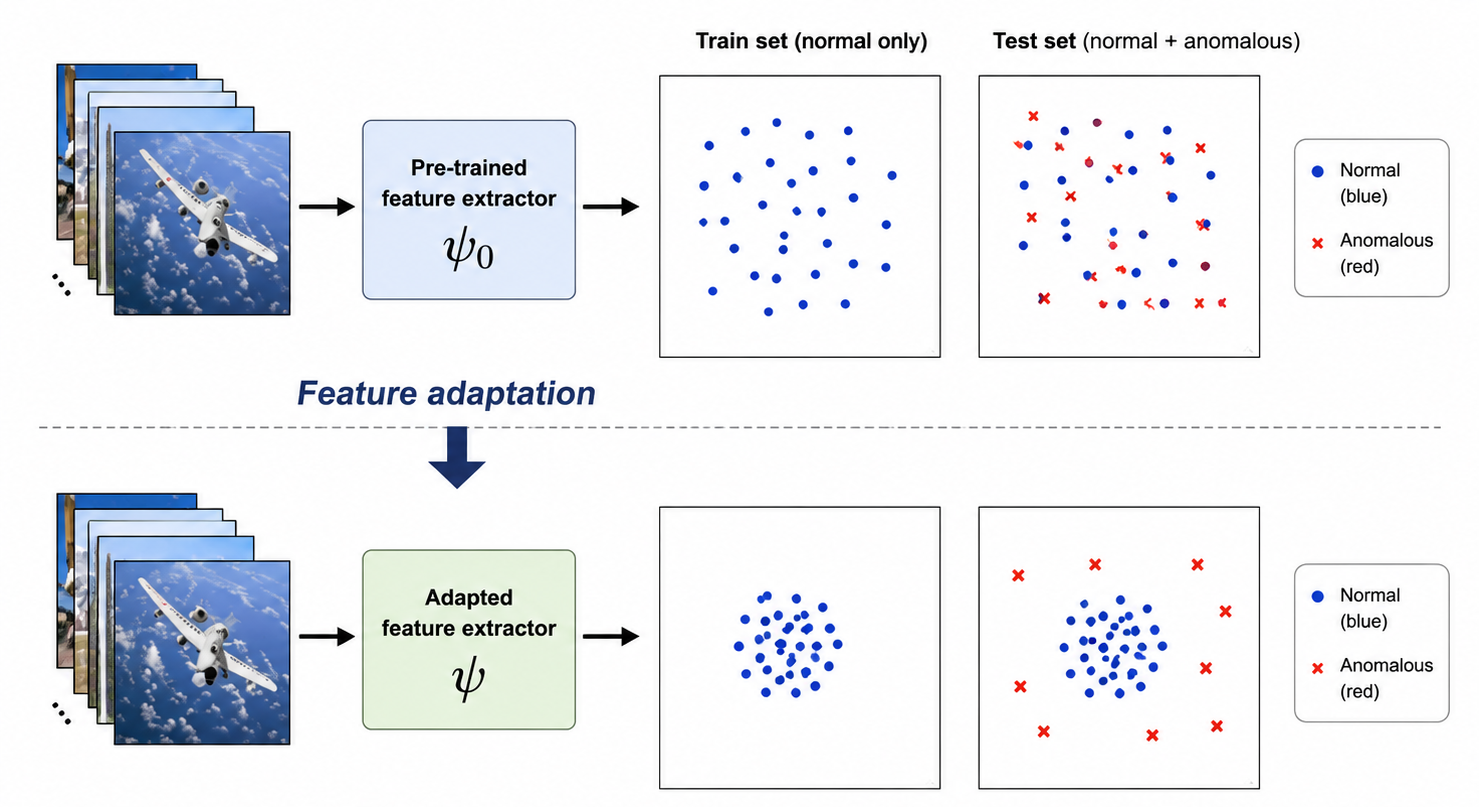}
    \caption{Conceptual illustration of feature
    adaptation from pretrained to compact normal
    representations, adapted from~\cite{reiss2021panda}.}
    \label{fig:adaptation_principle}
\end{figure}

\subsection{Image Pair Representation}

A single satellite image captures the instantaneous appearance of a
tropical cyclone. To incorporate temporal information, we construct
image pairs with a separation of three frames. In the present experiments, consecutive satellite image frames are separated by three hours. For each cyclone, the available images are first ordered according to their acquisition timestamps. Let the resulting image sequence be
$\mathcal{I}=\{I_0,I_1,\ldots,I_{N-1}\}$. The temporal pairs are
defined as
\begin{equation}
  X_t=(I_t,I_{t+s}), \qquad t=0,1,\ldots,N-s-1,
  \label{eq:temporal_pair}
\end{equation}
where $s=3$. Thus, a sequence containing $N$ images generates
$N-3$ temporal pairs. The separation is defined in terms of image indices; the corresponding actual time interval depends on the satellite acquisition timestamps.

The cyclone-centred image crops provided with the dataset are loaded as three-channel arrays, resized to $224\times224$ pixels and scaled to the range $[0,1]$. Each pair therefore represents two observations
of the same tropical cyclone separated by three frames. For subsequent analysis, the anomaly score computed for a pair is assigned to the earlier frame, indexed by $t$.

\subsection{Two-Stream Deep Feature Extraction}

An ImageNet-pretrained ResNet50 architecture~\cite{he2016resnet}
serves as the shared feature extractor in a temporal
pair. The original classification layer is removed, and global
average pooling produces a 2048-dimensional feature vector for
each observation:

\begin{equation}
\begin{aligned}
\mathbf{f}_t &= F_{\theta}(I_t),\\
\mathbf{f}_{t+s} &= F_{\theta}(I_{t+s}),
\end{aligned}
\label{eq:deep_features}
\end{equation}

where $F_{\theta}$ denotes the shared feature extraction network,
and $\mathbf{f}_t,\mathbf{f}_{t+s}\in\mathbb{R}^{2048}$.

The two feature vectors are concatenated to obtain a joint
temporal representation:

\begin{equation}
\mathbf{h}_t =
[\mathbf{f}_t;\mathbf{f}_{t+s}],
\qquad
\mathbf{h}_t\in\mathbb{R}^{4096}.
\label{eq:feature_concatenation}
\end{equation}

A trainable fully connected layer then projects this
4096-dimensional representation into a 2048-dimensional
embedding space. The projected feature is normalized as:

\begin{equation}
\mathbf{z}_t =
\frac{W_p\mathbf{h}_t+\mathbf{b}_p}
{\|W_p\mathbf{h}_t+\mathbf{b}_p\|_2},
\label{eq:feature_projection}
\end{equation}

where $W_p$ and $\mathbf{b}_p$ denote the projection weights
and bias, respectively. The resulting embedding represents
the combined information suitable for feature adaptation and anomaly scoring.

\subsection{Feature Adaptation}

The extracted features are adapted using a
compactness objective for pretrained features~\cite{reiss2021panda}.
Image pairs from the designated normal training group are encouraged
to occupy a compact region of the embedding space. The underlying
principle is illustrated in Fig.~\ref{fig:adaptation_principle}.
First, a reference center is computed from the initial embeddings
of the designated normal training pairs:

\begin{equation}
\mathbf{c}=
\frac{1}{N_n}
\sum_{i=1}^{N_n}\mathbf{z}_i^{(0)},
\label{eq:normal_centroid}
\end{equation}

where $N_n$ denotes the number of training pairs and
$\mathbf{z}_i^{(0)}$ is the initial embedding of the $i$th pair.
This reference centre is kept fixed during feature adaptation.

The compactness objective minimizes the squared Euclidean
distance between the adapted embeddings and the reference centre:

\begin{equation}
\mathcal{L}_{\mathrm{compact}}=
\frac{1}{B}
\sum_{i=1}^{B}
\|\mathbf{z}_i-\mathbf{c}\|_2^2,
\label{eq:compactness_loss}
\end{equation}

where $B$ denotes the batch size. This objective helps to generate a compact representation of the designated normal-reference cyclone observations.

To constrain changes to the pretrained model parameters, an
Elastic Weight Consolidation (EWC)~\cite{kirkpatrick2017ewc}
inspired regularization term is included:

\begin{equation}
\mathcal{L}_{\mathrm{EWC}}=
\frac{\lambda}{2}
\sum_j F_j(\theta_j-\theta_j^{(0)})^2,
\label{eq:ewc_loss}
\end{equation}

where $\theta_j$ and $\theta_j^{(0)}$ denote the current and
initial values of parameter $j$, respectively, and $F_j$
represents its approximate importance.

The overall adaptation objective is given by

\begin{equation}
\mathcal{L}_{\mathrm{total}}=
\mathcal{L}_{\mathrm{compact}}+
\mathcal{L}_{\mathrm{EWC}}.
\label{eq:total_loss}
\end{equation}

During optimization, the initial layers of the shared
backbone are kept frozen. The remaining backbone
layers and the projection layer are optimized using the
Adam optimizer.

\subsection{Anomaly Score Computation}

After feature adaptation, all image pairs from the four normal training cyclones are processed to construct a reference
bank of adapted embeddings. Each test-pair embedding is compared
with this training-only bank using the $k$-nearest-neighbour
($k$-NN) algorithm. 

For an embedding $\mathbf{z}_t$, the anomaly score is defined as:

\begin{equation}
A(t)=
\frac{1}{k}
\sum_{j=1}^{k}
\|\mathbf{z}_t-\mathbf{b}_j\|_2,
\label{eq:anomaly_score}
\end{equation}

where $\mathbf{b}_j$ denotes the $j$th nearest reference embedding.
In this study, $k$ is set to two.

A lower anomaly score indicates greater similarity to the normal
reference observations, whereas a higher score indicates unusual
temporal characteristics relative to the reference bank.
For visualization, an adaptive threshold is computed:

\begin{equation}
\tau=
\operatorname{median}(A)+1.5\sigma_A,
\label{eq:anomaly_threshold}
\end{equation}

where $\sigma_A$ denotes the standard deviation of the anomaly
scores within the cyclone sequence. This threshold
is used to highlight high-scoring observations in the anomaly
plots.

\subsection{Recurving Detection}

A candidate anchor is selected by identifying the maximum
anomaly score within each cyclone sequence:

\begin{equation}
\widehat{r}=
\underset{0\leq t<N-s}{\operatorname{arg\,max}}\,A(t).
\label{eq:recurving_localization}
\end{equation}

Here, $\widehat{r}$ denotes the earlier image index of the
temporal pair with the highest distance from the adapted
reference bank. Its correspondence with the supplied
reference recurving events is evaluated using a tolerance
of six frames.

The selected maximum provides one candidate anchor for each
test cyclone sequence. Since
each anomaly score is computed from a pair of images and
the selection considers the complete sequence, the resulting
localization is retrospective. It does not provide a
forecasting lead time or estimate geographic track
coordinates.

\section{Results and Discussion}
\label{sec:results}

\subsection{Dataset}

The satellite image sequences used in this study are
obtained from the dataset developed by
Puhan and co-authors in~\cite{bansal2024machband}. The selected dataset comprises infrared satellite image sequences from twelve tropical cyclones that occurred over the Bay of Bengal and the Arabian Sea between 2018 and 2021, along with their corresponding best-track observations from the India Meteorological Department (IMD). Of these, four cyclones are designated as the normal-reference training group and eight cyclones with reference recurving annotations are used for testing.

The satellite images were obtained from the Meteorological and Oceanographic Satellite Data Archival Centre (MOSDAC), Space Applications Centre, Indian Space Research Organisation (ISRO). They were acquired using the first infrared channel (IR1) of the INSAT-3DR satellite, which has a nominal spatial resolution of 4~km. The original dataset contains 8-bit grayscale images of size $1737\times1616$ pixels. In the original study, these images were cropped around the cyclone centre. The experiments use the existing cyclone-centred image
crops provided with the dataset. No additional cyclone-centred cropping is performed in the present implementation.
The cyclones considered in the present study are listed in Table~\ref{tab:cyclone_details}.

\begin{table}[htbp]
\centering
\caption{Details of the Tropical Cyclones Considered
in the Present Study}
\label{tab:cyclone_details}
\renewcommand{\arraystretch}{1.15}
\setlength{\tabcolsep}{5pt}

\setlength{\tabcolsep}{3pt}
\begin{tabular}{|c|l|c|c|c|l|}
\hline
\textbf{S.N.} & \textbf{Cyclone} & \textbf{Location}
& \textbf{Category} & \textbf{Year} 
& \textbf{Track Type} \\ \hline
1  & Yaas    & BOB & VSCS & 2021 & Non-recurving \\ \hline
2  & Gulab   & BOB & CS   & 2021 & Non-recurving \\ \hline
3  & Burevi  & BOB & CS   & 2020 & Non-recurving \\ \hline
4  & Amphan  & BOB & SuCS & 2020 & Non-recurving \\ \hline
5  & Fani    & BOB & ESCS & 2019 & Recurving     \\ \hline
6  & Jawad   & BOB & CS   & 2021 & Recurving     \\ \hline
7  & Maha    & AS  & ESCS & 2019 & Recurving     \\ \hline
8  & Titli   & BOB & VSCS & 2018 & Recurving     \\ \hline
9  & Shaheen & AS  & SCS  & 2021 & Recurving     \\ \hline
10 & Tauktae & AS  & ESCS & 2021 & Recurving     \\ \hline
11 & Nisarga & AS  & SCS  & 2020 & Recurving     \\ \hline
12 & Vayu    & AS  & VSCS & 2019 & Recurving     \\ \hline
\end{tabular}

\vspace{3pt}
\parbox{\columnwidth}{\footnotesize
AS: Arabian Sea; BOB: Bay of Bengal;
CS: Cyclonic Storm;
SCS: Severe Cyclonic Storm;
VSCS: Very Severe Cyclonic Storm;
ESCS: Extremely Severe Cyclonic Storm;
SuCS: Super Cyclonic Storm.
}
\end{table}

\begin{figure*}[!t]
    \centering
    \includegraphics[width=\textwidth]{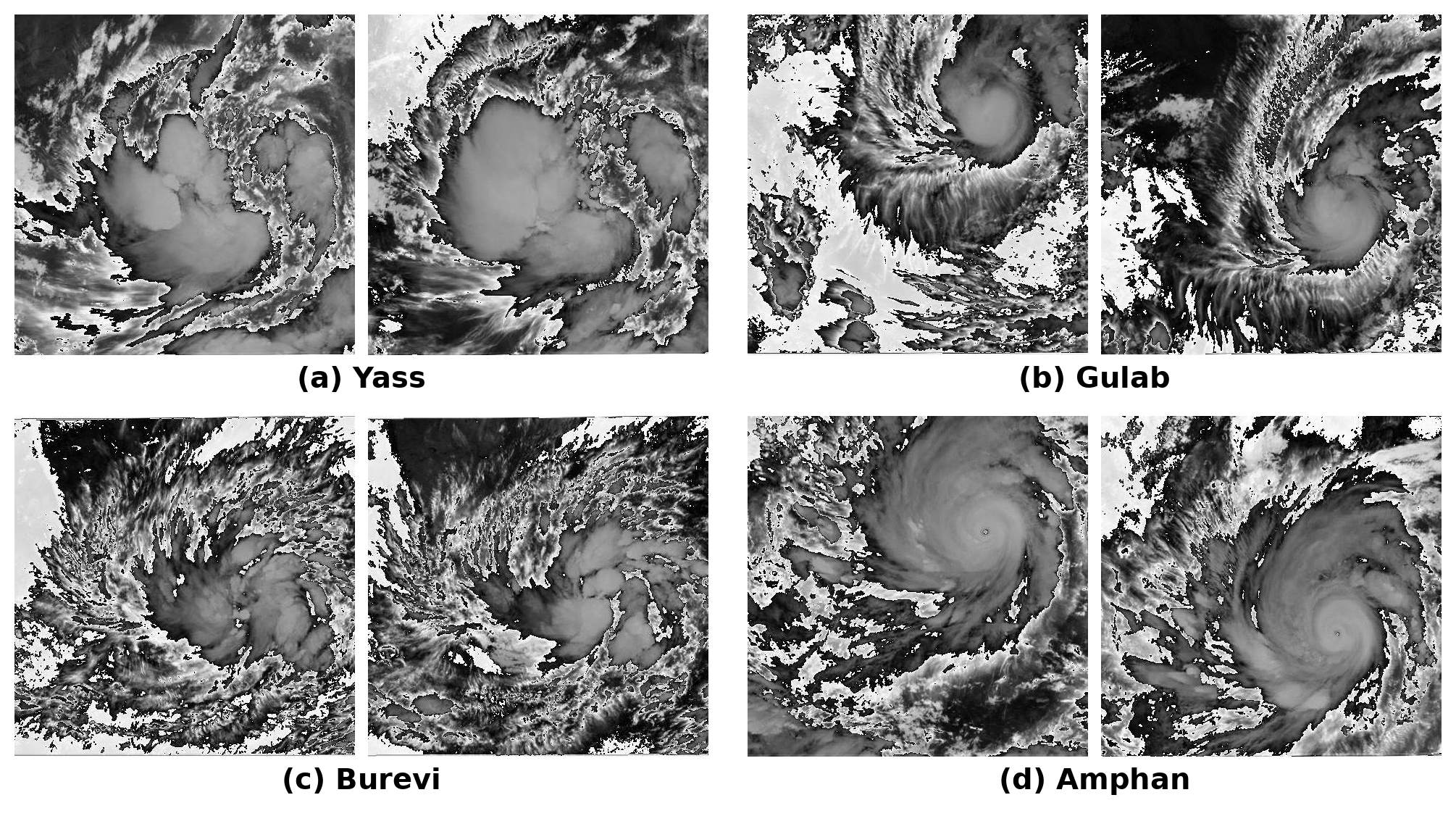}
    \caption{Representative satellite images from the
normal-reference training cyclones: (a) Yaas, (b) Gulab,
(c) Burevi and (d) Amphan.}
    \label{fig:training_input_examples}
\end{figure*}

The experimental partition is defined at the cyclone
level. Yaas, Gulab, Burevi and Amphan constitute the
designated normal-reference training group. Their image pairs are used to compute the initial reference centre, adapt the
feature extractor and construct the reference bank.
Representative satellite images from the four training
cyclones are shown in Fig.~\ref{fig:training_input_examples}.

\begin{figure*}[!t]
    \centering
    \includegraphics[width=0.75\textwidth]
    {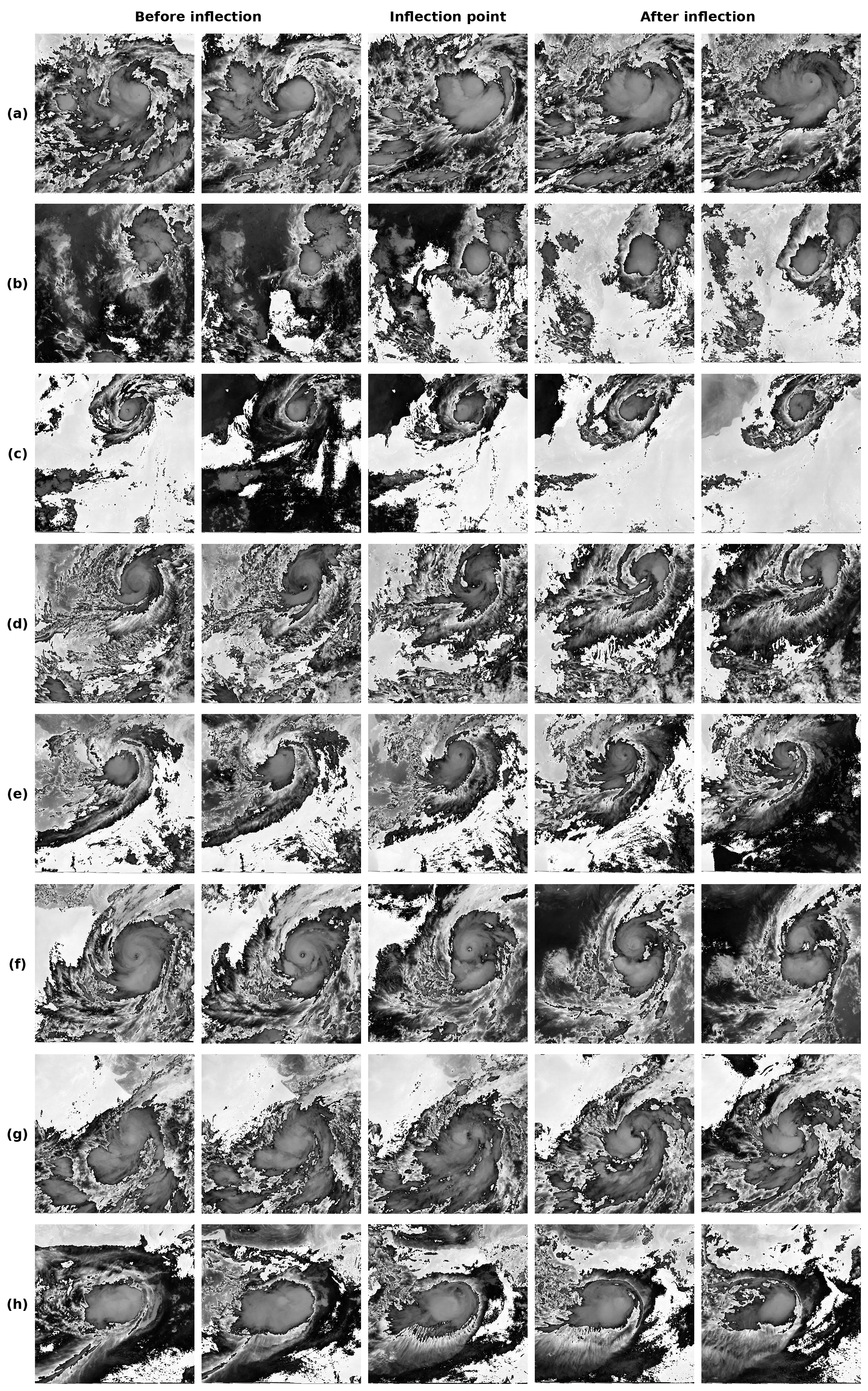}
    \caption{Temporal evolution of the eight test cyclones at recurving:
(a) Fani, (b) Jawad, (c) Maha, (d) Titli, (e) Shaheen,
(f) Tauktae, (g) Nisarga and (h) Vayu. The central column
shows the reference inflection point, with two observations
before and two after the event. Consecutive observations
are separated by three hours.}
    \label{fig:testing_input_examples}
\end{figure*}

The testing set consists of eight recurving tropical
cyclones: Fani, Jawad, Maha, Titli, Shaheen, Tauktae,
Nisarga and Vayu. Representative satellite image
sequences of these cyclones are shown in
Fig.~\ref{fig:testing_input_examples}. Each row
illustrates the temporal evolution of a cyclone around
its reference inflection point, with two 
images before the event, one corresponding to the
inflection point and two after the event. Consecutive
satellite observations shown in the figure are separated
by three hours. 
Temporal image pairs are constructed independently
within each cyclone sequence, ensuring that no cyclone
is shared between the training and testing sets.

\subsection{Experimental Setup}

The framework was implemented using TensorFlow. An
ImageNet-pretrained ResNet50 served as the shared feature
extractor, with its first 140 layers frozen during
adaptation. The existing cyclone-centred crops were loaded
as three-channel arrays, resized to $224\times224$ pixels
and scaled to $[0,1]$. Image pairs were constructed with
a frame separation of three. The concatenated
4096-dimensional features were projected into a
2048-dimensional embedding space and $L_2$-normalized.

Feature adaptation was performed using the four designated
normal training cyclones for ten epochs. The Adam optimizer
was used with a learning rate of $10^{-4}$ and a batch size
of 16. The EWC-inspired regularization coefficient was $10^4$.
The initial reference centre was kept fixed throughout
adaptation. After training, the training pairs were
re-encoded to construct the Euclidean nearest-neighbour
reference bank, with $k=2$. The hyperparameters
are summarized in Table~\ref{tab:experimental_parameters}.

\begin{table}[!t]
\centering
\caption{Experimental Configuration of the Proposed Framework}
\label{tab:experimental_parameters}
\renewcommand{\arraystretch}{1.15}
\begin{tabular}{|l|c|}
\hline
\textbf{Parameter} & \textbf{Value} \\ \hline
Backbone network & ResNet50 \\ \hline
Pretrained weights & ImageNet \\ \hline
Input image size & $224\times224\times3$ \\ \hline
Temporal frame separation & 3 \\ \hline
Concatenated feature dimension & 4096 \\ \hline
Embedding dimension & 2048 \\ \hline
Frozen backbone layers & 140 \\ \hline
Optimizer & Adam \\ \hline
Learning rate & $10^{-4}$ \\ \hline
Batch size & 16 \\ \hline
Training epochs & 10 \\ \hline
EWC-inspired coefficient ($\lambda$) & $10^4$ \\ \hline
Nearest neighbours ($k$) & 2 \\ \hline
Localization tolerance & $\pm6$ frames \\ \hline

\end{tabular}
\end{table}

\subsection{Performance Evaluation}

The performance evaluation examines the temporal
correspondence between the maximum anomaly-score anchor
and the reference recurving event indices.
The frame offset is defined as

\begin{equation}
E_f=
\begin{cases}
\displaystyle\min_{1\leq j\leq M}
|\widehat{r}-r_j|, & M>0,\\
\text{undefined}, & M=0.
\end{cases}
\label{eq:localization_criterion}
\end{equation}

where $\widehat{r}$ denotes the estimated anchor index,
$r_j$ represents the $j$th matched reference event index,
and $M$ is the number of matched reference events.
A localization match is considered successful when
$E_f\leq6$ frames. For $M=0$, no localization error
is assigned.

In addition to the absolute frame offset, the signed
frame difference ($\Delta f$) is calculated between the
estimated anchor and the selected reference event.
For cyclones with multiple matched reference events,
the comparison uses the reference associated with the
minimum absolute frame offset. A negative value
indicates an earlier response, a positive value indicates
a later response, and a zero value represents exact
alignment.

The localization criterion is defined in terms of image
indices. For the reported sequences with a three-hour
observation interval, the corresponding temporal
difference is expressed as $\Delta t=3\Delta f$ hours.
Thus, a difference of one frame corresponds to three
hours, while a difference of two frames corresponds to
six hours. Since only one global maximum is selected per cyclone, the evaluation examines the temporal correspondence
between the candidate anchor and the reference events
rather than cyclone-level classification performance.

\begin{figure*}[!t]
    \centering
    \includegraphics[width=\textwidth,height=0.55\textheight]
    {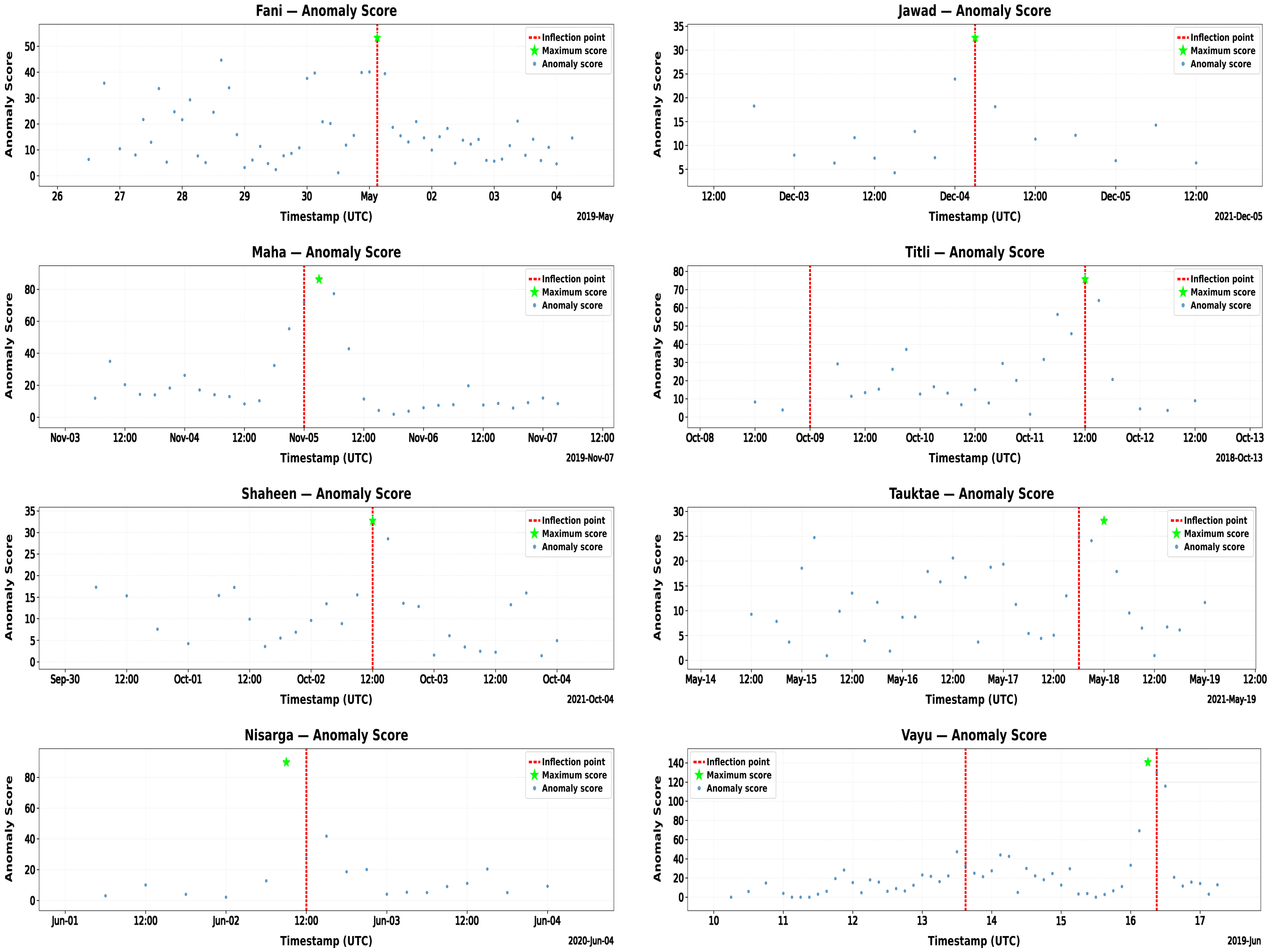}
    \caption{Anomaly-score sequences for the eight test
cyclones. Blue markers represent anomaly scores, red dashed
vertical lines indicate reference inflection points, and
green stars mark the maximum anomaly scores selected as
candidate temporal anchors.}
    \label{fig:recurving_anomaly_scores}
\end{figure*}

\subsection{Anomaly Score Analysis}
Figure~\ref{fig:recurving_anomaly_scores} presents the anomaly-score sequences for the eight test
cyclones: Fani, Jawad, Maha, Titli, Shaheen, Tauktae,
Nisarga and Vayu. The anomaly scores are assigned
to the earlier image of each temporal image pair.
The dashed vertical lines represent the reference
inflection points, while the highlighted global
maximum in each anomaly-score sequence represents
the estimated recurving anchor identified by the
proposed framework.

The anomaly-score magnitude and temporal distribution
vary across the test cyclones. A pronounced peak
indicates that the corresponding image pair exhibits
an unusual representation relative to the
normal reference bank. The occurrence of these peaks
near the reference inflection points suggests that
temporal variations in the cyclone cloud structure
may provide useful information for identifying
recurving events. However, a prominent anomaly peak
does not necessarily establish a change in cyclone
movement, as variations in intensity, convection and
cloud organization may also influence the anomaly
response~\cite{ebertuphoff2020evaluation,reichstein2019process}.

\begin{figure*}[!t]
    \centering
    \includegraphics[width=\textwidth]
    {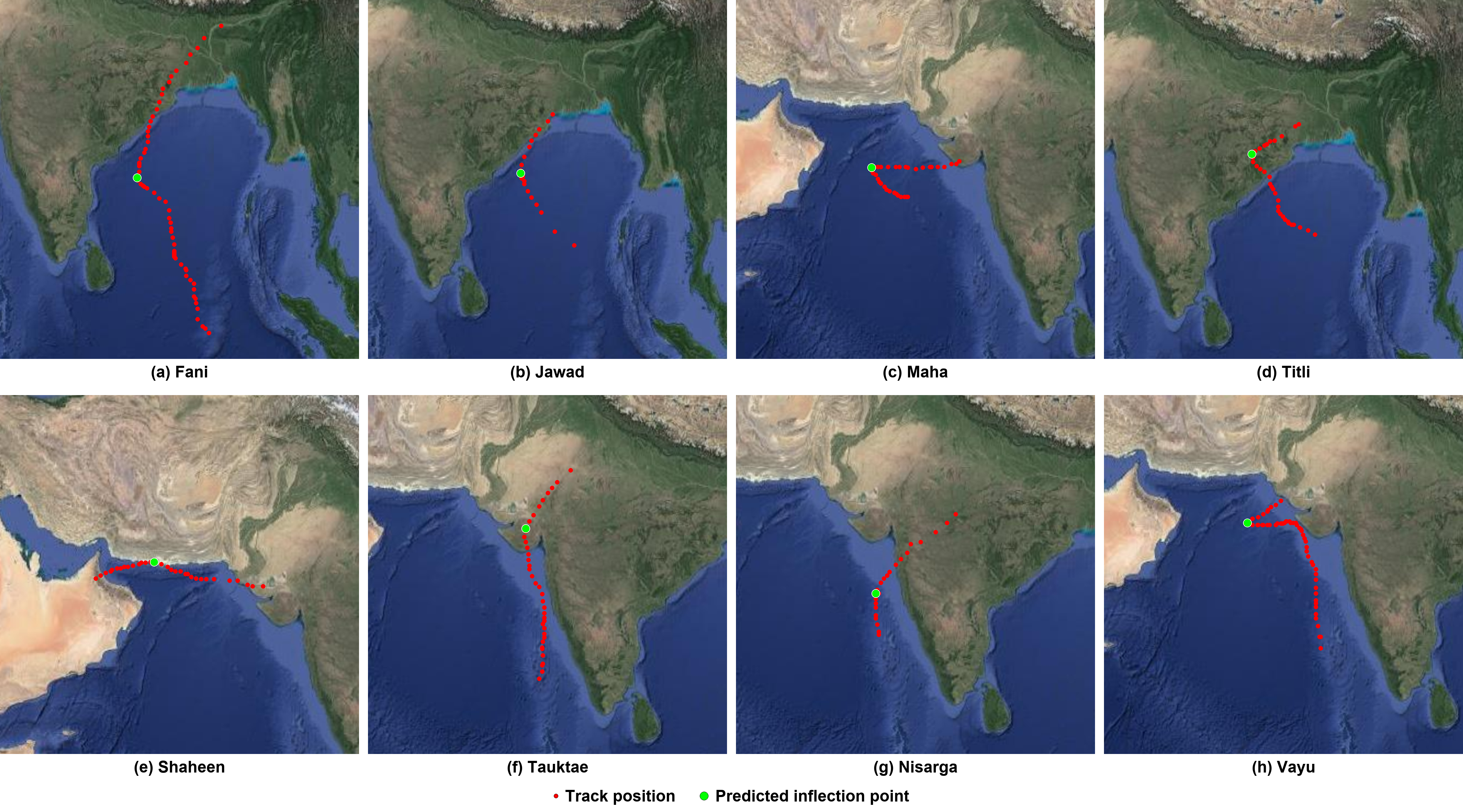}
    \caption{Geographical visualization of observed cyclone
tracks and their positions associated with the estimated
temporal recurving anchors for (a) Fani, (b) Jawad,
(c) Maha, (d) Titli, (e) Shaheen, (f) Tauktae,
(g) Nisarga and (h) Vayu. Red markers represent observed
cyclone positions, while green markers indicate the
observed track positions corresponding to the
model-estimated temporal anchors.}
    \label{fig:cyclone_track_predictions}
\end{figure*}

\subsection{Ground Truth Alignment Analysis}

The reference inflection points are used to examine
the temporal correspondence between the estimated
anomaly-score anchors and the reference recurving
events. The reference annotations do not participate
in feature adaptation or anomaly-score computation.
Alignment is evaluated using the peak-anchor criterion
in Eq.~\eqref{eq:localization_criterion}.
Table~\ref{tab:temporal_alignment} presents the temporal
correspondence between the reference and estimated
recurving anchors for the eight test cyclones. The
timestamps correspond to the respective frames used
in the anomaly-score analysis, together with their
signed frame offsets and corresponding temporal
differences.

\begin{table*}[!t]
\centering
\caption{Temporal localization results and timing discrepancies
for the eight test cyclones.}
\label{tab:temporal_alignment}
\renewcommand{\arraystretch}{1.17}
\setlength{\tabcolsep}{8pt}

\begin{tabular}{|l|c|c|c|c|}
\hline
\textbf{Cyclone} &
\textbf{Reference Anchor (UTC)} &
\textbf{Estimated Anchor (UTC)} &
\textbf{$\Delta f$ (frames)} &
\textbf{$\Delta t$ (hr)} \\ \hline

Fani
& 2019-05-01 03:00
& 2019-05-01 03:00
& 0 & 0 \\ \hline

Jawad
& 2021-12-04 03:00
& 2021-12-04 03:00
& 0 & 0 \\ \hline

Maha 
& 2019-11-05 00:00
& 2019-11-05 03:00
& $+1$ & $+3$ \\ \hline

Titli (later event)
& 2018-10-11 12:00
& 2018-10-11 12:00
& 0 & 0 \\ \hline

Shaheen
& 2021-10-02 12:00
& 2021-10-02 12:00
& 0 & 0 \\ \hline

Tauktae
& 2021-05-17 18:00
& 2021-05-18 00:00
& $+2$ & $+6$ \\ \hline

Nisarga
& 2020-06-02 12:00
& 2020-06-02 09:00
& $-1$ & $-3$ \\ \hline

Vayu (later event)
& 2019-06-16 09:00
& 2019-06-16 06:00
& $-1$ & $-3$ \\ \hline

\end{tabular}

\vspace{3pt}
\begin{minipage}{0.94\textwidth}
\footnotesize
$\Delta f$ and $\Delta t$ denote the signed frame offset
and corresponding temporal discrepancy, respectively.
Negative and positive values indicate earlier and later
anomaly responses relative to the selected reference
anchor. One frame corresponds to three hours on the
reported sampling grid.
\end{minipage}
\end{table*}

For Fani, Jawad and Shaheen, the maximum anomaly scores
coincide with their corresponding reference inflection
points. In the case of Titli, the maximum anomaly score
aligns with the second reference inflection point. These results
indicate that the temporal deviations identified
by the proposed framework correspond closely to the
reported changes in cyclone movement.
For Nisarga and Vayu, the maximum anomaly scores occur
one frame before the selected reference inflection
points, corresponding to a temporal difference of
three hours. For Nisarga, the estimated anchor occurs
at 09:00~UTC on 2 June 2020, whereas the reference
anchor is at 12:00~UTC. In the case of Vayu, the anomaly
maximum associated with the later recurving event
occurs at 06:00~UTC on 16 June 2019, preceding the
reference anchor at 09:00~UTC. 
Although Titli and Vayu exhibit two reference
inflection points each, the proposed framework
identifies only one per cyclone due to the selection
of the global maximum anomaly score.

For Maha, the maximum anomaly score occurs at
03:00~UTC on 5 November 2019, one frame after the
selected reference anchor at 00:00~UTC, corresponding
to a delay of three hours. Tauktae exhibits the
largest discrepancy of two frames, with the maximum
anomaly score occurring at 00:00~UTC on 18 May 2021,
six hours after the reference anchor at 18:00~UTC
on 17 May 2021. The reference timestamp for Tauktae
represents the later boundary of the reported
recurving interval during landfall. 
The overall temporal agreement between the estimated
and reference recurving anchors is summarized in
Table~\ref{tab:summary_alignment}.

\begin{table}
\centering
\caption{Summary of temporal localization agreement with
reference recurving events.}
\label{tab:summary_alignment}
\renewcommand{\arraystretch}{1.15}
\setlength{\tabcolsep}{3.5pt}

\begin{tabular}{|c|c|c|c|}
\hline
\textbf{Absolute} &
\textbf{Time} &
\textbf{Cases} &
\textbf{Agreement} \\
\textbf{Frame Error} &
\textbf{Equivalent} &
& \\ \hline

$0$       & $0$~hr       & 4/8 & 50.0\% \\ \hline
$\leq 1$  & $\leq 3$~hr  & 7/8 & 87.5\% \\ \hline
$\leq 2$  & $\leq 6$~hr  & 8/8 & 100.0\% \\ \hline

\end{tabular}
\end{table}

The overall results suggest that temporal variations
in cyclone-centred satellite imagery can provide useful
indicators of cyclone recurving. Nevertheless, the
selection of a single maximum anomaly score limits
the identification of multiple recurving events within
a cyclone sequence. Furthermore, structural variations
associated with cyclone intensity and land interaction
may also contribute to the anomaly response.

\subsection{Geographical Visualization of Estimated Recurving Points}

To further examine the correspondence between the
identified anomaly-score anchors and changes in cyclone
movement, the estimated recurving points are visualized
along the observed geographical tracks of the eight
test cyclones.
Figure~\ref{fig:cyclone_track_predictions} presents the
observed tracks of Fani, Jawad, Maha, Titli, Shaheen,
Tauktae, Nisarga and Vayu. The red markers represent
the observed cyclone positions, while the green
markers indicate the geographical locations
corresponding to the recurving points estimated by
the proposed framework.
The estimated recurving points are located near
regions exhibiting changes in cyclone movement.
This geographical visualization provides a qualitative
representation of the correspondence between temporal
anomalies in satellite imagery and directional
changes in cyclone trajectories.

\section{Conclusion}
\label{sec:conclusion}

This study investigated a two-stream temporal anomaly detection
framework for identifying candidate tropical cyclone recurving
points from satellite image sequences. Using pretrained ResNet50
features, compactness-based adaptation and nearest-neighbour
scoring, the framework was evaluated on twelve cyclones, with
four used for normal-reference training and eight for testing.
Exact temporal alignment was obtained for four test cyclones. All eight estimates were within six hours of their
selected reference anchors.
The results indicate the potential of satellite-based
anomaly analysis for recurving localization.
However, selecting a single global maximum limits the detection
of multiple recurving events. Future work will explore
multiple-peak localization, the integration of cyclone motion
and environmental information, and evaluation on more diverse datasets.

\section*{Acknowledgment}

The authors gratefully acknowledge the support provided by
the Indian Institute of Technology Bhubaneswar and the
Ministry of Earth Sciences (MoES), Government of India,
in carrying out this research. The authors also thank the
Meteorological and Oceanographic Satellite Data Archival
Centre (MOSDAC), Indian Space Research Organisation (ISRO),
for providing the satellite imagery, and the India
Meteorological Department (IMD) for providing the
cyclone best-track data.

\bibliographystyle{IEEEtran}
\bibliography{bibliography}

\end{document}